\documentclass[conference]{IEEEtran}
\IEEEoverridecommandlockouts
\usepackage{tabularx}
\usepackage{multirow}
\usepackage{multicol}
\usepackage{xcolor,colortbl}
\usepackage[T1]{fontenc}
\usepackage{pifont}
\usepackage{color,soul}

\usepackage{cite}
\usepackage{amsmath,amssymb,amsfonts}
\usepackage{algorithmic}
\usepackage{graphicx}
\usepackage{textcomp}
\usepackage{xcolor}
\def\BibTeX{{\rm B\kern-.05em{\sc i\kern-.025em b}\kern-.08em
    T\kern-.1667em\lower.7ex\hbox{E}\kern-.125emX}}

\usepackage{url}
\usepackage{tikz}

\newcommand\copyrighttext{%
  \footnotesize \textcopyright{} 2026 IEEE. Personal use of this material is permitted. 
  Permission from IEEE must be obtained for all other uses, in any current or future media, 
  including reprinting/republishing this material for advertising or promotional purposes, 
  creating new collective works, for resale or redistribution to servers or lists, 
  or reuse of any copyrighted component of this work in other works. 
  DOI: \url{https://doi.org/10.1109/CONECCT68978.2026.11700577}} 

\newcommand\copyrightnotice{%
\begin{tikzpicture}[remember picture,overlay]
  \node[anchor=south, yshift=20pt, text width=\textwidth, align=justify] at (current page.south) {\copyrighttext};
\end{tikzpicture}%
}

\begin{document}

\title{SAGE-Net: Surrounding context Aware Gender and Age Estimation Network for Mobile Devices\\
% {\footnotesize \textsuperscript{*}Note: Sub-titles are not captured for https://ieeexplore.ieee.org  and
}

\author{
\IEEEauthorblockN{Shwetank Choudhary}
\IEEEauthorblockA{\textit{Samsung R \& D Institute} \\
 Bangalore, India \\
 sj.choudhary@samsung.com}
\and
\IEEEauthorblockN{Dhruvil Megha}
\IEEEauthorblockA{\textit{Samsung R \& D Institute} \\
 Bangalore, India \\
 d.megha@samsung.com}
\and
\IEEEauthorblockN{Dhairya Modi}
\IEEEauthorblockA{\textit{Samsung R \& D Institute} \\
 Bangalore, India \\
 modi.yatin@samsung.com}
\and
\IEEEauthorblockN{Abhay Shukralia}
\IEEEauthorblockA{\textit{Samsung R \& D Institute} \\
 Bangalore, India \\
 a.shukralia@samsung.com}
\and
\IEEEauthorblockN{Himanshu Arora}
\IEEEauthorblockA{\textit{Samsung R \& D Institute} \\
 Bangalore, India \\
 him.arora@samsung.com}
}

\maketitle
\copyrightnotice

\begin{abstract}
Estimating age and gender from face images in real-world conditions is inherently difficult, as performance is often affected by variations in lighting, facial orientation, and background clutter. While transformers excel at these tasks, their computational cost and size hinder edge deployment. We propose SAGE-Net, a lightweight network for joint age and gender estimation. The framework employs a MobileViT backbone with task-specific spatial attention to extract discriminative features for age and gender, which are subsequently fused through a cross-attention mechanism to enable selective information sharing while preserving task-specific feature separability. We also explore the role of surrounding context and show that contextual cues significantly improve both tasks. To address the noise introduced by additional context, we propose a blur-based training strategy that jointly leverages raw and blurred samples, leading to more robust feature learning. For age estimation, we further propose Normalized Ordinal Log Loss which ensures meaningful penalties for both nearby and distant errors. We conduct extensive ablation studies to analyze the impact of context scales and training strategies. Experimental results demonstrate that SAGE-Net achieves state-of-the-art gender classification on Adience and FairFace, with significant age estimation improvements on Adience and UTKFace, despite using 90\% fewer parameters.
\end{abstract}


\section{Introduction}
The ability to accurately infer demographic attributes such as age and gender through facial analysis is a long standing challenge in computer vision with applications in security, personalization, targeted advertising, etc. Key challenges in detection are posed
by variations in uncontrolled environment in the form of pose, lighting, image quality, partial face visibility etc. Age estimation is further challenged due to facial features not
being uniform across different regions, races and modified due to face makeup. Hence, there is need for robust models that
can account for variations and still provide desirable performance. Despite substantial progress, designing models that are both accurate and computationally efficient remains a challenge, 
particularly for resource-constrained edge devices.

Previous papers have addressed the gender as binary classification and age prediction as either classification or regression problem. Many popular works consider age as a classification
with predicting age range instead of actual age. Age-range is more logical considering the fact that predicting actual age has low accuracy even at human level. Also, the face features
distribution for same age differs across regions, races which makes exact age prediction difficult task. From modelling perspective, classification tasks are much simpler to train and converge than
regression task. In this paper, we adopt age range classification considering wide range of bench marking works and dataset availability.

\begin{figure*}[ht]
  \centering
  \includegraphics[width=\linewidth]{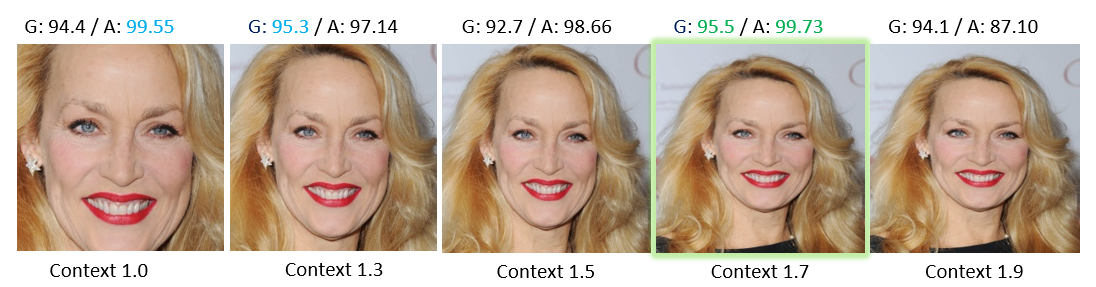}
  \caption{ Impact of surrounding context on model confidence scores for Gender (G) and Age (A), with best and second-best score highlighted in green and blue text respectively.}
  \label{fig:teasure}
\end{figure*}

%Related work%

Early attempts at age and gender estimation primarily relied on handcrafted features such as local binary patterns and support vector machines \cite{ahonen2006face}. With the advent of deep learning, CNN-based methods have significantly improved accuracy. \cite{levi2015age} demonstrated the use of convolutional networks for joint age and gender classification. evaluating their approach on the Adience\cite{Adience} dataset, which contains age and gender as classes.
The network they implemented is a convolutional model
with two fully-connected layers. It achieves an accuracy
of 50.7 ± 5.1 for age. With significant advancements in
computer vision neural networks, many methods have been
developed.\cite{rothe2016dex} introduced the DEX model, leveraging large-scale datasets for robust age prediction. \cite{niu2016ordinal,abdolrashidi2020agegenderpredictionface} further explored the ordinal nature of age by designing a multi-output CNN framework. Recently, attention-based strategies have been introduced to focus on discriminative facial regions, as shown by \cite{liu2018attention}, who highlighted the benefits of spatial attention in capturing age-specific cues.

Recently, transformer-based models have gained traction in visual recognition tasks. \cite{gao2021lightweight} adapted lightweight vision transformers for age estimation, demonstrating their potential in balancing efficiency and accuracy. MiVOLO-D1 \cite{mivolod1} is a hybrid CNN-ViT architecture specifically designed for age and gender estimation. Although it demonstrates state-of-the-art performance for age and gender estimation, it relies on combined face–body inputs. This dependency makes it less suitable for applications constrained to facial imagery alone.

Existing methods often rely on heavy backbones and mostly overlook contextual cues beyond the facial region \cite{mivolod1}. While the face provides primary evidence, surrounding context (e.g., hairs, face contour, background cues) can provide complementary signals,
 especially when facial features are ambiguous. However, incorporating context naively can introduce noise \cite{mivolod1} and degrade performance. Moreover robust training strategies remains underexplored in this domain.

To address these challenges, we introduce SAGE-Net (Surrounding context Aware Gender and Age Estimation Network), a lightweight multitask model designed for mobile devices. The key contributions of this work are as follows:
\begin{figure*}[ht]
  \centering
  \includegraphics[width=\linewidth]{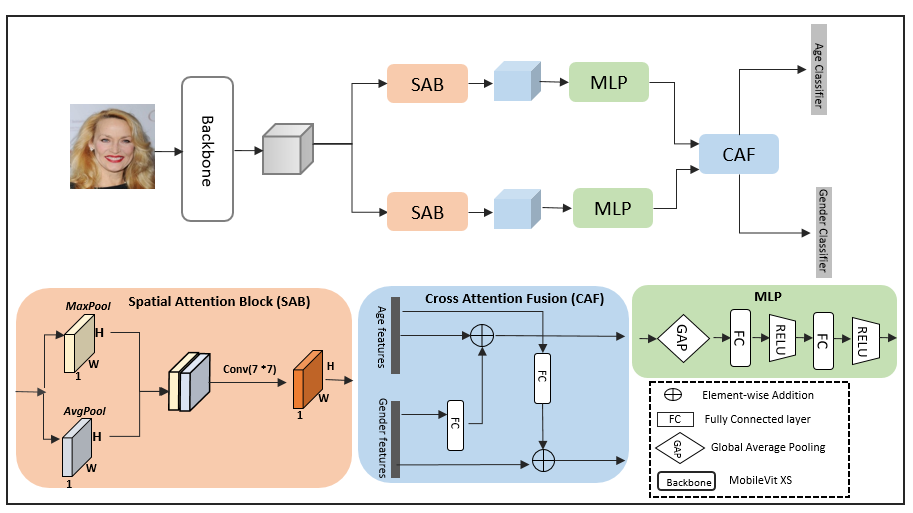}
  \caption{ Proposed SAGE-Net architecture}
  \label{fig:model_architecture}
\end{figure*}

\begin{itemize} 
\item 
We propose a lightweight \textit{Joint Gender Age Estimation} model based on \textbf{MobileNetViT }\footnote{we have used XS variant}\cite{mehta2022}, enhanced with a \textbf{Task-Specific Spatial Attention Block (SAB)} for localized feature refinement and a \textbf{Cross-Attention Fusion (CAF)} module that adaptively integrates age and gender features.

\item 
We employ a \textbf{Hybrid Training Strategy} with blurred (background only) and non-blurred facial datasets to suppress background bias and enhance model generalization to real-world conditions.

\item 
% We introduce the \textbf{Normalized Ordinal Logloss (N-OLL)}, a novel loss function that explicitly encodes the ordinal relationship between age classes. N-OLL significantly improves prediction accuracy by reinforcing \textit{one-off age estimation} adherence through probabilistic modeling of age transitions. 
We introduce \textbf{Normalized Ordinal Logloss (N-OLL)}, novel loss that meaningfully penalize both nearby and far away classes overcoming the limitation of OLL.

\item
Extensive experiments on benchmark datasets demonstrate the effectiveness of our model, while ablation studies verify the contribution of each component.
\end{itemize}

\section{Methodology}
\subsection{Architecture}
\label{sec:format}

The proposed architecture, illustrated in figure \ref{fig:model_architecture}, consists of three primary components: a MobileViT-XS feature extractor (FE-block), a task-specific Spatial Attention Block (SAB), and a Cross-Attention Fusion module (CAF) for integrating age and gender features. We adopt MobileViT as the backbone due to its favorable balance between accuracy and computational efficiency. MobileViT synergistically combines lightweight convolutional layers with transformer blocks, enabling the model to capture both local facial structures and long-range dependencies, which are crucial for effective demographic feature learning.

To improve task-specific discrimination in SAGE-Net, we integrate spatial attention modules on top of the shared MobileViT backbone. These modules adaptively highlight facial regions most relevant to each task. for instance, hair and outline cues for gender, and localized texture or contour details for age. This selective focus enhances robustness and prediction accuracy in the multitask framework.

Consider an Input image I which is resized to $256 \times 256 \times 3$ is fed to the FE-block. FE-block output an feature volume F of size $8 \times 8 \times 384$

\begin{equation} \label{FE_EQUATION}
F_{8 \times 8 \times 384} = FE(I_{256 \times 256 \times 3})
\end{equation}

This feature volume is passed through the task specific SAB modules to produce attention outputs of identical dimensions, denoted as $F^{G}$  (Gender) and $F^{A}$ (Age). As shown in \ref{fig:model_architecture} the SAB module consist of Max Pool layer and Avg Pool layer whose output are concatinated and passed from 7*7 Convlution to generate the Spatially attented features.

\begin{equation} \label{SA_GENDER_EQUATION}
F^{G}_{8 \times 8 \times 384} = SAB^{G}(F_{8 \times 8 \times 384})
\end{equation}

\begin{equation} \label{SA_AGE_EQUATION}
F^{A}_{8 \times 8 \times 384} = SAB^{A}(F_{8 \times 8 \times 384})
\end{equation}

The output feature map of SAB module is feed to MLP to generate compact 1D feature vectors for each task. MLP module comprises of Global Average Pooling (GAP) followed by two Dense layers of size 256 and 128 with ReLU Activation. The resulting output vectors, denoted as $O^{G}_{128}$ and $O^{G}_{128}$.

\begin{equation} \label{DENSE_GENDER_EQUATION}
O^{G}_{128} = MLP^{G}(O^{G}_{128})
\end{equation}

\begin{equation} \label{DENSE_AGE_EQUATION}
O^{A}_{128} = MLP^{A}(O^{A}_{128})
\end{equation}

CAF module receives both age and gender feature vectors from MLP layers as input and employs cross-attention to integrate them, producing refined features that leverage the shared information between the two tasks.

\begin{equation} \label{DENSE_GENDER_EQUATION}
O^{G}_{128}, O^{A}_{128} = CAF(O^{G}_{128}, O^{A}_{128})
\end{equation}

$O^{G}_{128}, O^{A}_{128}$  passes through respective classification layers to get the prediction.

\begin{equation} \label{DENSE_GENDER_EQUATION}
Pred^{G}_{1} = Sigmoid^{G}_{1}(O^{G}_{128})
\end{equation}

\begin{equation} \label{DENSE_AGE_EQUATION}
Pred^{A}_{C} = Softmax^{A}_{C}(O^{A}_{128})
\end{equation}

\begin{figure}[h]
  \centering
  \includegraphics[width = \linewidth]{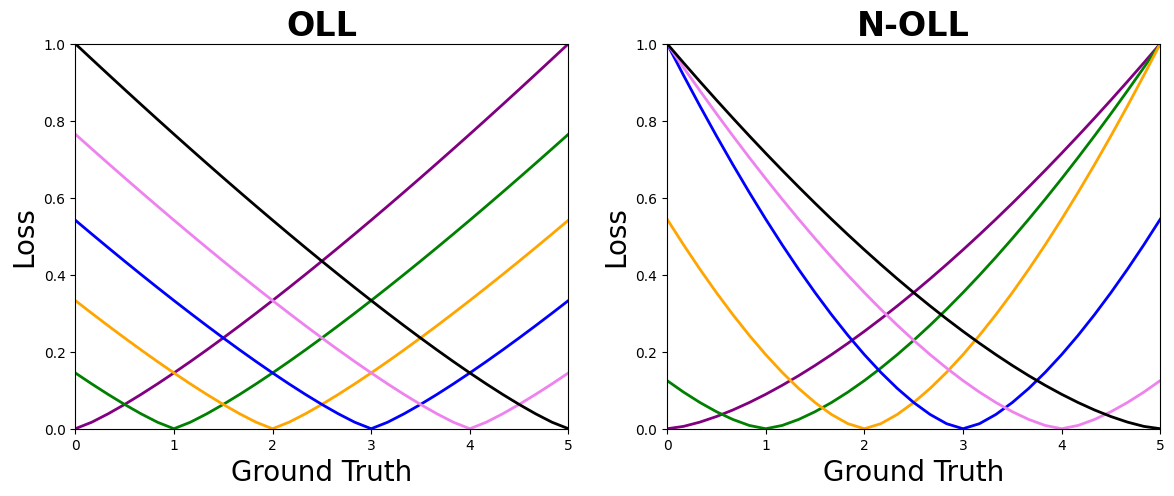}
  \caption{ Loss curve comparison for $\alpha$ = 1.2}
  \label{fig:loss_graph}
\end{figure}
\subsection{Normalized Ordinal Logloss (N-OLL)}
Age labels are naturally ordered, with each category following a sequential progression. Ordinal Log Loss (OLL)\cite{Cao_2020,2021_OLL_headpose,2020_gait_age_oll,shaham2021deepordinalregressionusing} is widely used for age estimation as it penalizes large deviations between predicted and true classes. However, OLL under-penalizes nearby misclassifications, limiting its effectiveness for fine-grained age estimation. We address this by introducing Normalized OLL (N-OLL), which applies normalized distance-based weights to smooth the penalty distribution. This ensures meaningful penalties for both nearby and distant errors, leading to improved overall performance compared to plain OLL.

\begin{equation}
\resizebox{0.9\linewidth}{!}{$\displaystyle
\mathcal{L} = \frac{1}{N} \sum_{n=1}^{N} 
\left[ 
- (K-1) \cdot 
\frac{
    \sum_{k=1}^{K} \left|k - k_n^*\right|^\alpha \log(1 - \hat{y}_{n,k})
}{
    \max_{j \in \{1,\dots,K\}} \left|j - k_n^*\right|^\alpha
}
\right]
$}
\end{equation}

\begin{itemize}
    \item $\hat{y}_{n,k} = clip(y_{pred}^{(n,k)}, \epsilon, 1-\epsilon)$, with $\epsilon = 10^{-7}$
    
    \item $k_n^* = \arg\max(\mathbf{y}^{(n)}_{true}) \in \{1,\dots,K\}$
    
    \item $K$ is the total number of ordinal classes
    
    \item $\alpha$ is the distance weighting exponent

\end{itemize}

Figure \ref{fig:loss_graph} presents a comparison of the loss curves under similar settings. It can be observed that N-OLL imposes stronger penalties on predictions that deviate significantly from the ground truth, while properly penalizing nearby classes in comparison to OLL.

% image start
\begin{figure}[h]
  \centering
  \includegraphics[width=\linewidth]{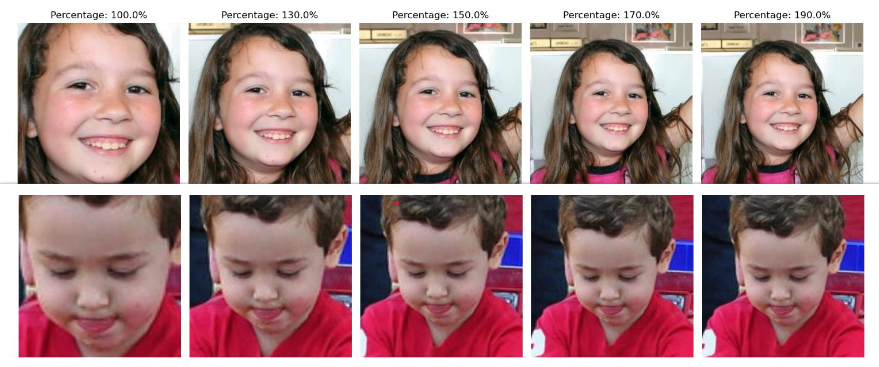}
  \caption{ Surrounding Context wise example for Fairface Dataset. Left most images with context 1.0 represents original image with provided face box. It can be seen as surrounding context increase, additional face features such as hair, face layout become visible. With the increasing context, gender differentiation become easier.}
  \label{fig:context_img}
\end{figure}
% image end

\subsection{Data Pre-processing}
First step in data processing involves extracting face from the given image. We use the provided cordinates to extract facebox for UTKFace and adience dataset. For Fairface dataset, we use RatinaNet to extract face cordinates.

\paragraph{\textbf{Additional Surrounding Context}}
We extend face box by an identified threshold to get additional surrounding context. Suppose (x1,y1 and x2,y2) are the coordinates of extracted face box. New coordinates post additional context extraction can be get by extending the threshold value equally along width and height.\par
In our experiments, we tested our method with various threshold values for surrounding context extraction, ranging from 1.0 to 1.9.
Figure \ref{fig:context_img} shows the visibility and easiness of identifying the age and gender of the person when surrounding context is added because the fully visibility of hair, ear and neck helps . 1.0 means original image with face box and 1.9 means additional 90\% context surrounding face box.\par
In our study, we found optimal value for surrounding context is 1.7 which generalizes well across dataset and provides best performance. We capture our ablation details in Section 3.

\begin{figure}[h]
  \centering
  \includegraphics[width=\linewidth]{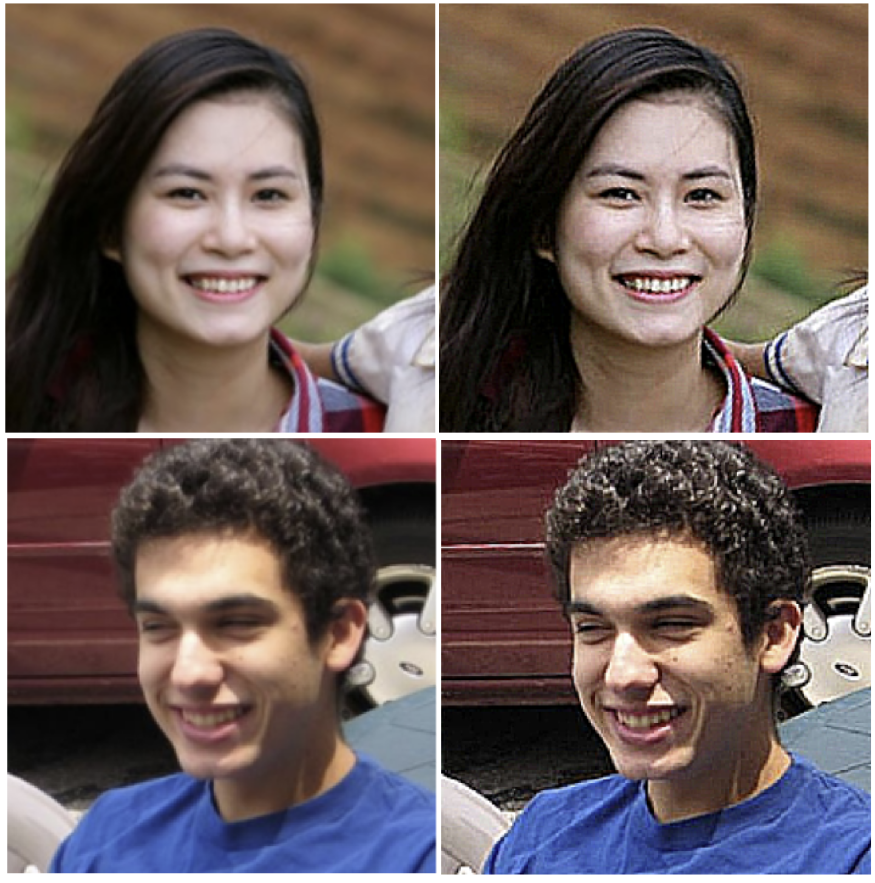}
  \caption{ Un-Sharp masking results on Fairface dataset. Left image represents original image and right is output of USM. It can be seen that face features become sharpen helping model to differentiate easier}
  
\end{figure}
\paragraph{\textbf{Un-sharp masking (USM)}} Unsharp Masking is an image processing technique which is used to sharpen image. USM is particularly useful for blurry images. We apply USM on input face image
to sharpen the face features which enable model to see and learn features in more discriminate way. Some of examples for USM are shown in figure 5.

\paragraph{\textbf{Blur Background Data generation}}  As discussed in the work, additional surrounding context introduces noise in model training. Model starts learning background features of the training data 
along with face features so model needs to be regularized to avoid noise learning. To force the model to focus only on face features, we introduce blur background training samples along with original image data. \par
We generate blur background samples for whole of the training data. During training, for each image model sees its two versions: original with background and that with blur background.
This provides few advantages:\par
1) Forces the model only on face features and not to learn background features.\par 
2) Additional data weakly act as augmented data and regularize the model parameters to avoid
overfitting. 

% \subsection{Pre-training} Solving a related pretext task before actual training helps model converge faster and show improved performance. In our work, we use MobileNetv2 as backbone which is trained on world knowledge and not on the face data. So, to enable backbone to see face data, we defined a simple binary pretext task fro detecting face vs non-face. For face data, we use respective training dataset for benchmarks and for non-face dataset, we user random 1500 samples from scene data set. Pre-training provided following advantages. 1) Model is able to differentiate between facial and non-facial features. 2) Due to pre-training model adjusted its weights for face data. 3) Pretext task enables quick peek about the training data which help model start with knowledge instead of random initialization. For pre-training, we trained the model only for 2 epochs with learning rate 10-3. Same model is then adopted for age and classification task. 

\subsection{Dynamic Augmentation}
To all the  experiments conducted in this study, we apply augmentation in during training time. So, each image in a batch passed through augmentation pipeline before being fed to model. This allows the model to see random image for each step in every epoch and helps improves model generalization capability. We apply following augmentations during training process.
\begin{itemize}
\item Augmentation is applied with p >= 0.5 i.e. only on 50\% of total samples in a batch
\item Random central crop with values ranging from 0.6 to 1.0
\item Random brightens with value ranging between 0 to 1.0. Brightness is only applied for p > 0.6 i.e. only on 40\% of total samples in a batch
\end{itemize}

\begin{figure}[h]
  \centering
  \includegraphics[width=\linewidth]{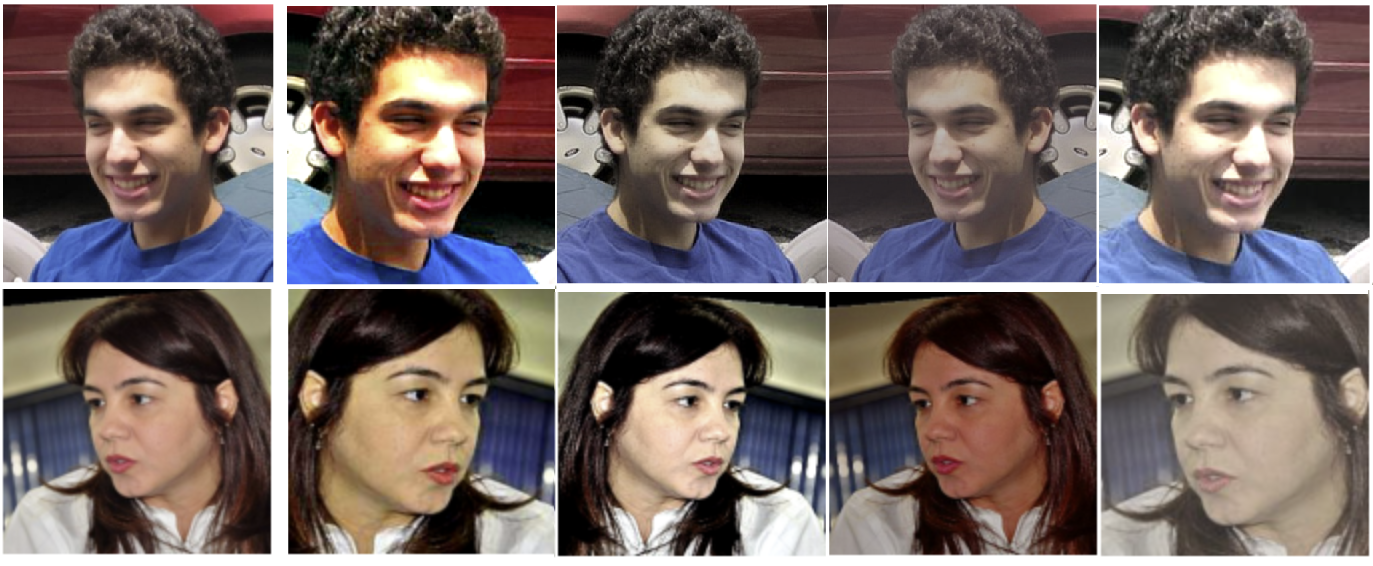}
  \caption{ Different augmented image as seen by model
during each epoch for Fairface dataset }
  
\end{figure}

\section{Experiments}

\subsection{Dataset}

We evaluated our model on three widely used benchmark datasets: UTKFace\cite{UTKFace}, Adience\cite{Adience}, and FairFace\cite{Fairface}.For fair comparison, the experimental setup for UTKFace and Adience followed a similar configuration to that used in the MiVolo-D1 \cite{mivolod1}. FairFace, which provides a balanced demographic distribution, was used with its predefined split.

% \begin{figure}[t]
%   \centering
%   \includegraphics[width=\linewidth]{images/racewise_utkface.png}
%   \caption{ UTKface race wise Age distribution}
%   \Description{A woman and a girl in white dresses sit in an open car.}
% \end{figure}

\subsubsection{Fairface}
\label{fairface}
The Fairface dataset comprises of 97,698 images divided into 86,744 training and 10,954 validation splits. Fairface provides ground truth along with the images and consists of age, gender and race. Dataset provides age distributed into 9 classes and well balanced across 7 races also an equal distribution of female and male for an unbias gender training. Testing accuracy for age and gender is calculated on validation split provided by the fairface as done by other works for fair benchmarking of our approach.

\subsubsection{Adience}
\label{adience}
The Adience dataset comprises of 16228 images with 2079 unique faces divided into 5 folds. It provides ground truth of age and gender for the images with age distributed into 8 classes (0-2, 4-6, 8-12, 15-20, 25-32, 38-43, 48-53, and 60-100). We produce 5 fold cross validation results by averaging testing accuracy of each fold taken separately and remaining folds for training.

\subsubsection{UTKFace}
\label{utkface}
The UTKface dataset comprises of 24102 images with ground truths for exact age, gender, and race of the image. Exact age values for all images across 5 races are provided which serves the purpose of regression based age identification task.
We utilise random 20\% split of data as testing for age range 20-60

\subsection{Implementation details}

We use Tensorflow 2.15.0 framework for experimentation
and model development. All experiments are carried
out on NVIDIA GeForce GTX 1080 Ti GPUs.

We adopted a two-phase training strategy. In the first phase, the backbone layers were unfrozen, enabling end-to-end training so that the backbone could learn feature representations shared across both tasks. In the second phase, we performed task-specific fine-tuning by freezing the backbone and selectively updating only the task-specific layers.

The model was trained for 200 epochs  in each phase with adam optimizer. An initial learning rate of 1e-3 was used during the first phase, followed by 1e-4 for the task-specific fine-tuning phase. To facilitate better convergence and ensure continuous improvement, we incorporated a learning rate scheduler with a patience of 5 epochs, meaning the learning rate was automatically reduced by a factor 0.8 if the validation loss failed to improve for five consecutive epochs. For N-OLL, we used $\alpha$ =1.2.

\subsection{Evaluation Metrics}
\label{evaluation_metrics}
To evaluate our model performance on benchmark datasets, we  utilize accuracy metric for both age and gender tasks. For our on-device model, we present inference time, pipeline latency and peak RAM usage for age and gender. We also evaluate age range prediction performance as One-Off accuracy which is commonly used by previous works for age range classification task. This metric is particularly useful in scenarios where minor classification deviations are acceptable.
\begin{enumerate}
    \item \textbf{Accuracy}: 
    Let $N$ be the total number of images.
Let $a_i$ be an indicator variable representing whether the $i$-th data point or image was correctly classified.
We define $a_i$ as:
\[
a_i = 
\begin{cases} 
1 & \text{if the } i\text{-th data point is correctly classified} \\
0 & \text{otherwise}
\end{cases}
\]
The accuracy can be represented as the proportion of correctly classified images out of the total number of images. Mathematically, this can be expressed as:

\[
\text{Accuracy} = \frac{\sum_{i=1}^{N} a_i}{N}
\]

    \item \textbf{One-Off Accuracy}: Let $N$ be the total number of data points.
Let $y_i$ be the actual label of the $i$-th data point.
Let $\hat{y}_i$ be the predicted label of the $i$-th data point.

We define $b_i$ as an indicator variable representing whether the $i$-th data point is correctly classified or within one deviation of the actual label:
\[
b_i = 
\begin{cases} 
1 & \text{if } |\hat{y}_i - y_i| \leq 1 \\
0 & \text{otherwise}
\end{cases}
\]
The one-off accuracy can be represented as the proportion of data points that are correctly classified or within one deviation of the actual label out of the total number of data points. Mathematically, this can be expressed as:

{\small
\begin{equation}
\text{One-Off} = \frac{1}{N}\sum_{i=1}^{N} b_i \quad \text{where} \quad b_i = \begin{cases} 
1, & \text{if } |\hat{y}_i - y_i| \leq 1 \\
0, & \text{otherwise}
\end{cases}
\end{equation}
}
\end{enumerate}

\begin{table}[ht]
\centering
\footnotesize
\setlength{\tabcolsep}{4pt}
\begin{tabular}{|c|c|c|c|c|c|}
    \hline
    \textbf{Dataset} & \textbf{Model} & \textbf{Params} & \textbf{Gender} & \textbf{Age} & \textbf{One-off} \\ \hline
    \multirow{2}{*}{UTKface} 
        & FairFace \cite{Fairface} & 21.8M & 93.5 & 57.6 & -- \\
        & VOLO-D1 \cite{mivolod1} & 25.8M & \textbf{97.69} & 69.78 & -- \\
        & SAGE-Net & 2.2M & 94.90 & \textbf{70.26} & 96.18 \\ \hline
    \multirow{2}{*}{Adience}
        & CNN\cite{levi2015age} & -- & 86.8 & 50.7 & 84.7 \\
        & MWR\cite{shin2022movingwindowregressionnovel} & 21.8M & -- & 62.60 & -- \\  
        & VOLO-D1\cite{mivolod1} & 25.8M & 95.73 & 61.06 & -- \\
        & CNN-ELM \cite{2017CNN-ELM}& --& 88 & 52.5 & -- \\
        & MLP \cite{2021MLP_Kim}& 0.9M & 90.66 & 60.86 & -- \\
        & SAGE-Net & 2.2M & \textbf{95.75} & \textbf{65.83} & 95.98 \\ \hline
    \multirow{3}{*}{FairFace}
        & FairFace\cite{Fairface} & 25.8M & 94.20 & \textbf{59.70} & -- \\
        & SAGE-Net & 2.2M & \textbf{94.26} & 58.19 & 94.94 \\
        \hline
\end{tabular}
\vspace*{3mm}
\caption{Comparison of gender and age classification performance across models and datasets. Bold indicates best performance for each dataset.}
\label{tab:main_table}
\end{table}

\subsection{Results and Analysis}

To assess the efficacy of our proposed model, we conducted a comparative analysis against several baseline and state-of-the-art (SOTA) methods across the UTKFace, Adience, and FairFace datasets. The results are summarized in Table~\ref{tab:main_table}.

On the UTKFace dataset, SAGE-Net achieves a performance improvement of 0.68\% over the SOTA VOLO-D1 model, while utilizing approximately 90\% fewer parameters. On the Adience dataset, the proposed model demonstrates a significant enhancement, surpassing VOLO-D1 by over 7\%. Additionally, SAGE-Net outperforms both baseline and SOTA models in gender classification tasks on both the FairFace and Adience datasets.

VOLO-D1 introduced Mi-VOLO-D1 as an alternative architecture that necessitates both facial and bodily features as inputs. To ensure a fair comparison, we exclusively evaluated the variant of VOLO-D1 that relies solely on facial features, aligning with the input constraints of our proposed model.

\begin{table}[h]
\centering
\renewcommand{\arraystretch}{1.0} % Reduce row spacing
\small % Reduce font size
\begin{tabular}{|p{2.9cm}|c|c|c|}
\hline
\multicolumn{1}{|c|}{\textbf{Settings}} & \textbf{Param} & \multicolumn{2}{c|}{\textbf{Accuracy (\%)} } \\ 
\cline{3-4}
 &  & \textbf{Gender} & \textbf{Age} \\
\hline
 Baseline & 2.19M & 92.01 & 65.51 \\ \hline
 + Background Blur & 2.19M & 93.80 & 66.01 \\ \hline
 + Dynamic Aug & 2.19M & 93.67 & 66.50 \\ \hline
 + Context & 2.19M & 94.42 & 67.75 \\ \hline
 + N-OLL & 2.19M & 94.30 & 68.92 \\ \hline
 + SAB & 2.19M & 94.72 & 69.64 \\ \hline
\rowcolor{lightgray}
 + CAF (SAGE-Net) & 2.2M & 94.90 & 70.26 \\ \hline
\end{tabular}
\vspace*{3mm}
\caption{Ablation study of pipeline components on UTKFace}
\label{tab:abalation_study}
\end{table}

\subsection{Ablation Study}

A detailed ablation study of the architectural components is provided in Table~\ref{tab:abalation_study}. The results indicate that the inclusion of all proposed components yields the highest performance.

\begin{figure}[h]
  \centering
  \includegraphics[width = \linewidth]{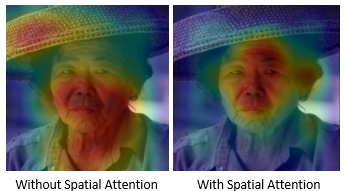}
  \caption{ Heatmap visualization of the gender specific spatial attention module }
  \label{fig:spatial_attention_impact}
\end{figure}

Furthermore, we examined the impact of the task-specific spatial attention module through heatmap analysis, as illustrated in Figure~\ref{fig:spatial_attention_impact}. The spatial attention module enables the model to focus more on facial features rather than background elements, thereby enhancing overall performance.

\begin{table}[ht]
\centering
\renewcommand{\arraystretch}{1.0} % Reduce row spacing
\small % Reduce font size
\begin{tabular}{|c|c|c|}
\hline
\textbf{Loss Function} & \textbf{Age Accuracy} & \textbf{Age One-off} \\
\hline
CCE & 69.97 & 95.56 \\
\hline
OLL\cite{castagnos-etal-2022-simple} & 70.02 & 95.68 \\
\hline
N-OLL& \textbf{70.26} & \textbf{96.18} \\
\hline
\end{tabular}
\vspace*{3mm}
\caption{Comparison of Loss functions on UTKFace}
\label{tab:loss_comparison}
\end{table}

We also conducted a comparative analysis of various loss functions explored in this study. Table~\ref{tab:loss_comparison} demonstrates that the proposed N-OLL loss outperforms both the baseline OLL and Cross Entropy (CCE) loss.

\begin{figure}[h]
  \centering
  \includegraphics[scale=0.2]{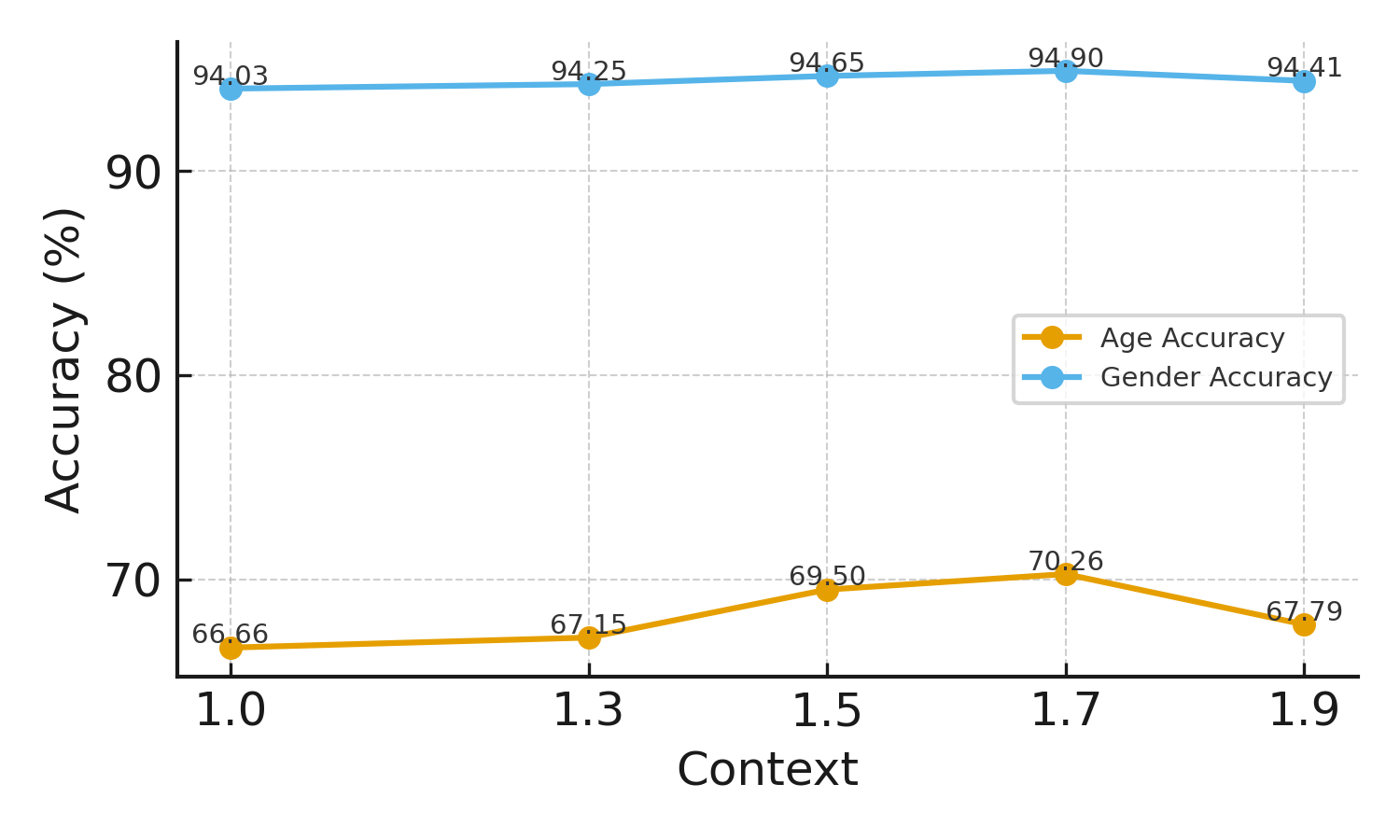}
  \caption{ Analysis of context on UTKFace for age and gender}
  \label{fig:ablation_context}
\end{figure}

Additionally, we investigated the effect of varying contextual information on model performance, as depicted in Figure~\ref{fig:ablation_context}. The results reveal that incorporating 70\% additional surrounding context yields the best performance. Similarly, figure \ref{fig:teasure} illustrates that model confidence improves with increasing surrounding context. This aligns with human perception, as additional facial features such as hair and face contours enhance the clarity of age and gender cues.

% % image start
% \begin{figure*}[ht]
%   \centering
%   \includegraphics[width=\linewidth]{images/context_prob.png}
%   \caption{Images depicting context wise face starting from 1.0 to 1.9 and corresponding Context wise Probability Score}
%   \label{fig:context_wise_probability}
% \end{figure*}
% % image end

\subsection{On-device performance}
\begin{table}[h]
    \centering
    \begin{tabular}{|c|c|c|c|c|c|}
        \hline
        \multirow{2}{*}{Model} & \multirow{2}{*}{FLOPs} & \multirow{2}{*}{Size} & \multirow{2}{*}{Attributes} & \multirow{2}{*}{KPI}\\
        & & & &\\
        \hline
        \multirow{2}{*}{SAGE-Net} & \multirow{2}{*}{0.61M} & \multirow{2}{*}{1.1MB}  & Latency(model) & 40ms \\
        \cline{4-5}
        \multirow{2}{*}{} &  &  & Latency(pipeline) & 100ms \\
        \cline{4-5}
        & & & Peak RAM usage & \multirow{2}{*}{45MB} \\
        & & & (5 Images 5MB size each) &\\
        \hline
    \end{tabular}
    \vspace*{3mm}
    \caption{Ondevice performance of our model for SAGENet}
    \label{tab:model_comparison}
\end{table}

Our end-to-end on-device pipeline is evaluated on a Samsung S24 Ultra smartphone (Android SDK 35, 12 GB RAM, 256 GB ROM, Octa-core, Snapdragon 8 Gen 3 chip). SAGE-Net model,trained using tensorlfow framework and quantised using tensorflow-lite framework, reports an on-device State Of The Art (SOTA) gender classification accuracy of $94.8$\% and a comparable age classification accuracy of $58.8$\% with 1.1 million model parameters, which is only about $4.62$\%, of the parameters as compared to the previous SOTA, thus reducing the model size by $95.38$\%.We tested on 5 images, each of 5MB size. The model inference time was 40ms and the overall inference time was 100ms; while the RAM usage was around 25 MB.
\label{on-device}

\section{Conclusion}
In this work, we introduced SAGE-Net, a lightweight network for estimating age and gender from context-aware facial images. To improve performance, we proposed a novel training pipeline that incorporates a background-blurring strategy and N-OLL loss allowing the model to deliver strong results while remaining computationally efficient. As future work, we aim to extend our approach to the more challenging task of age and gender estimation from low-quality images.

\bibliographystyle{IEEEbib}
\bibliography{refs}

\end{document}